\documentclass[a4paper,twoside]{article}

\usepackage{epsfig}
\usepackage{subcaption}
\usepackage{calc}
\usepackage{amssymb}
\usepackage{amstext}
\usepackage{amsmath}
\usepackage{amsthm}

\newtheorem{proposition}{Proposition}
\usepackage{multicol}
\usepackage{pslatex}
\usepackage{apalike}
\usepackage{algorithm2e}
\usepackage[bottom]{footmisc}
\usepackage{booktabs}
\usepackage{multirow}
\usepackage{xcolor}
\usepackage{SCITEPRESS}     

\begin{document}

\title{Rotation-Robust Aerial Person Detection with Merged Per-Angle Adapters}

\author{\authorname{Aglind Reka\sup{1}\orcidAuthor{0009-0003-6841-2984}, Benoit Lagadec\sup{1}, Matthieu Saumard\sup{2}\orcidAuthor{0000-0001-7615-707X}, Isabelle Manighetti\sup{3}, Eric Granger\sup{4}\orcidAuthor{0000-0001-6116-7945} and Fran\c{c}ois Br\'{e}mond\sup{1}}
\affiliation{\sup{1}Inria, Universit\'{e} C\^{o}te d'Azur, Sophia Antipolis, France}
\affiliation{\sup{2}LabISEN, VISION-AD, ISEN Ouest, 29200 Brest, France}
\affiliation{\sup{3}G\'{e}oazur, Universit\'{e} C\^{o}te d'Azur, Sophia Antipolis, France}
\affiliation{\sup{4}LIVIA, Department of Systems Engineering, ETS Montreal, Canada}
\email{aglind.reka@inria.fr, benoit.lagadec@inria.fr, matthieu.saumard@isen-ouest.yncrea.fr, manighetti@geoazur.unice.fr, eric.granger@etsmtl.ca, Francois.Bremond@inria.fr}
}

\keywords{Aerial Person Detection, Rotation Robustness, Low-Rank Adapters, Knowledge Distillation, Drone Imagery, Search and Rescue.}

\abstract{After a disaster, drones help search for survivors, and finding someone quickly can save their
life. But state-of-the-art detectors are trained on upright people. Seen from above,
a person can lie at any angle, and be missed. Running the detector on rotated copies multiplies inference time. Retraining on rotated images does not fix the
problem: a rotated pixel grid never lines up with the original, and the description the network computes moves.
We propose a training procedure instead. It takes a trained detector and returns one with the same architecture, size and speed; only its weights change.
We leave the detector frozen and add six corrections, one for each
orientation, twenty degrees apart. Slowly updated copies of the detector describe the rotated views, and the description of the original image is pulled towards theirs.
We also estimate each annotated person's orientation, so every training image can be rotated to put that person exactly at the desired angle. Finally, we average the corrections and fold them into the detector, and nothing extra remains at inference.
On CIFAR-10 and an aerial subset of DOTA the movement is cut by
more than half. On NOMAD it gains $1.2$ mAP@50 over the base detector.}

\onecolumn \maketitle \normalsize \setcounter{footnote}{0} \vfill

\section{\uppercase{Introduction}}
\label{sec:introduction}

Drones are used to search for people after natural disasters, where finding a victim quickly can determine whether they survive. Aerial platforms roll and move continuously, and from above a person's orientation in the image also depends on the direction they are lying or walking, so people appear at arbitrary in-plane orientations~\cite{zhu2021detection}. The situation is most acute when the camera looks straight down: from directly above there is no up or down, and a person on the ground can point in any direction. This setting is doubly hard at high altitude, where pedestrians occupy only a handful of pixels, and the detector operates near the limit of available information~\cite{tong2020recent}. Detectors trained predominantly on upright people consequently miss precisely the cases that matter most. The natural response is to train on more rotated images. We show that this has a limit: rotation on a pixel grid is only approximate, and the error it introduces is not removed by training on rotated images (Sec.~\ref{sec:detection-results}).

On a discrete pixel grid, rotation is implemented through interpolation and padding. The resulting operator is not invertible, and it does not commute with convolution. Rotating an input and then extracting features is therefore not equivalent to extracting features and then rotating them. Prior work has shown that CNNs are surprisingly fragile to small image transformations~\cite{AZU}. We extend this observation by showing that the resampling error introduced by rotation induces a systematic, predictable shift of the feature-space centroid across rotation angles,  a shift that standard rotation augmentation does not remove.

A common architectural response is to build equivariance directly into the network through group-equivariant~\cite{TCO} or steerable~\cite{TCO3,weiler2019general} convolutions, or to
warp inputs towards a canonical pose with spatial transformer networks~\cite{JAD}. We include a steerable network among our baselines~\cite{weiler2019general}. It proves the weakest of the 
methods we compare, though it is also the only one that cannot start from pretrained
weights (Sec.~\ref{sec:detection-results}). A related idea is to train a network against a slowly updated copy of
itself, so that differently transformed versions of the same image are pushed to
agree~\cite{tarvainen2017mean}. But people at different angles are not represented in the
same way inside the network; each angle has its own place. A single copy gives one target
for all angles at once, which pulls those places together and erases the differences between them.
We propose a training strategy. It takes a detector that has already been trained and returns one of the same architecture, size and inference cost; only some of its weights change. The detector stays frozen, and six small corrections are trained on top of it: one for the original image, and one for each of five rotated views of it. Each rotated view also has its own slowly updated copy of the detector, with that view's correction, and the features computed on the original image are pulled towards the features these copies compute on the rotated views. At the end the corrections are averaged into the weights, so nothing is added at inference. What separates this from rotation augmentation is that each rotated view shows a single orientation rather than a mixture: we measure the orientation of every annotated person and rotate each crop so that the person lands exactly on that view's angle, whereas augmentation rotates by a fixed or random angle regardless of where the person started.

\noindent\textbf{The main contributions are summarized as follows.}\\
\noindent\textbf{(1)} It is shown, in theory and in experiment, that rotating an image on a pixel grid shifts the feature-space centroid, and that rotation augmentation does not remove the shift. \\
\noindent\textbf{(2)} 
Our training strategy suppresses this shift. The detector's weights are frozen during training, and one small trainable correction is added for each angle. Each rotated angle also has its own slowly updated copy of the detector, with that angle's correction. The description of the original image is pulled towards the description each copy computes at its angle, so that a person is described inside the network in much the same way whatever their angle, without forcing every angle to look the same. When training ends, the corrections are averaged and folded into the detector's weights: the deployed model keeps the original architecture, number of parameters and inference cost, and only the weights of the adapted layers change.\\
\noindent\textbf{(3)} Per-person orientation labels are created for aerial imagery and used to rotate each training crop by the difference between the teacher's angle and the person's measured orientation, so that every teacher sees people at its own angle instead of an arbitrary one.\\
\noindent\textbf{(4)} We measure the feature-space centroid shift directly on images from CIFAR-10~\cite{krizhevsky2009learning} and an
aerial subset of DOTA~\cite{XIA}. Experiments show that training on rotated images does not remove it, while our strategy reduces it by more than half. We then apply the strategy to detection on NOMAD~\cite{russell2024nomad} (aerial person detection, 10--90\,m), where it improves mAP@50 by $1.2$ over the detector we started from (YOLO26m), stable across four seeds, and by $1.4$ over rotation augmentation, with no added time or memory at inference.\footnote{Code: github.com/aglindreka/rotation-robust-adapters}

\section{\uppercase{Related Work}} \label{sec:Related_Work}

\noindent\textbf{Rotation Invariance and Equivariance in CNNs.}
Standard CNNs are not rotation-equivariant. Discrete rotation involves
resampling and zero-padding, which is non-invertible and does not commute
with convolution. Azulay and Weiss showed that even small
transformations cause large output changes~\cite{AZU}, consistent with our observation of
rotation-induced centroid shift. Similar fragility has been demonstrated for
simple translations and rotations used as adversarial perturbations~\cite{LEN}.
Group-equivariant CNNs~\cite{TCO} enforce exact equivariance under discrete
rotation groups via parameter tying. Steerable~\cite{TCO3} and
spherical~\cite{TCO2} CNNs extend this to continuous and richer symmetry
groups. These architectures assume idealized rotation operators and do not
address the interpolation and boundary artifacts of real discrete rotation. As
a result, they may still exhibit centroid drift in practice. Spatial
Transformer Networks~\cite{JAD} instead learn to warp inputs toward a
canonical pose, but the warping is applied at the input level and does not guarantee that internal feature representations remain aligned across rotation angles.

\noindent\textbf{Rotation Augmentation.}
The standard remedy for rotated inputs is to rotate training images, so that
the network observes each object at many orientations. This requires no
architectural change and no additional inference cost, which makes it a strong
and widely used baseline. Its limitations are that the model must devote
capacity to representing every orientation explicitly, and that the resulting
operating point differs from that of a detector trained on upright data.

\noindent\textbf{Knowledge Distillation and Consistency Training.}
Knowledge distillation transfers information from a teacher to a student through
soft targets~\cite{hinton2015distilling} and has been extended to
detection~\cite{HZH} and online mutual learning~\cite{XZH}. Mean Teacher~\cite{tarvainen2017mean} keeps a single EMA copy of the whole network as the teacher, and asks the student to match the teacher's predictions on two randomly perturbed versions of the same input, mainly to learn from unlabelled data. We keep its EMA update but change three things. First, there are five teachers, one per rotation angle, and each one averages only the adapter for its own angle, on top of the frozen detector (Eq.~\eqref{eq:ema}). Second, a teacher and the student are compared on different views of the same tile: the teacher sees the tile rotated so that the annotated person lands on its angle, and its features are the target for the student's features on the original tile. Third, in detection the predictions are not matched; only the per-channel averages of the three feature maps passed to the detection head are (Eq.~\eqref{eq:centroid}). The teachers are used only during training, and the adapters are then merged into a single detector (Eq.~\eqref{eq:merge}). Table~\ref{tab:rotation-accurate} compares against a single EMA teacher on CIFAR-10 and against Mean Teacher on DOTA.

\noindent\textbf{Parameter-Efficient Adaptation and Weight Averaging.}
LoRA~\cite{hu2022lora} keeps a network frozen and learns a small correction to it instead.
The correction is cheap to store, and once training is over it can be added back into the
original weights, so the model costs nothing extra to run. That makes it easy to keep
several versions of the same network side by side, one small correction each, without
copying the network itself.

\noindent\textbf{Aerial and Small-Object Detection.}
Drone imagery is challenging due to small object size and viewpoint
variability~\cite{zhu2021detection}. Existing approaches improve small-object
detection through scale adaptation~\cite{XYU}, slicing-based
inference~\cite{FCA}, or multimodal representations~\cite{ZHA}, which fuses
complementary modalities through a dynamic adaptation mechanism tailored to
small aerial objects. As surveyed in~\cite{tong2020recent}, these methods
target scale and resolution but not the feature instability induced by image
rotation.

\section{\uppercase{Theoretical Aspects: Rotation-Induced Centroid Drift}}
\label{sec:theory}
\subsection{Motivation}

If $\hat{\Sigma}_\theta$ denotes rotation by angle $\theta$ and
$A$ the convolution mapping to feature space, then
$A\hat{\Sigma}_\theta \neq \hat{\Sigma}_\theta A$, implying that rotated inputs
do not preserve their feature representations.

A consequence is a systematic shift of the feature-space centroid with rotation
angle. Even with extensive augmentation, networks tend to form angle-dependent
sub-clusters rather than a single invariant manifold. Motivated by this
observation, we seek to preserve these local structures while reducing their
relative displacement through rotation-aware supervision. This idea forms the
basis of the angle-specialized multi-teacher framework introduced next.

\subsection{Rotation in Pixel Space is a Degraded Permutation}

Let $X\in\mathbb{R}^{N\times N}$ and let $\mathrm{vec}(X)\in\mathbb{R}^{N^2}$ denote its vectorization. A continuous rotation $\mathrm{rot}_\theta$ must be approximated on a discrete pixel grid. This can be modeled as a permutation with missing assignments:
\begin{equation}
\mathrm{vec}\big(\mathrm{rot}_\theta(X)\big)=\hat{\Sigma}\,\mathrm{vec}(X),
\end{equation}
where $\hat{\Sigma}\in\mathbb{R}^{N^2\times N^2}$ is not a true permutation matrix unless $\theta\in \tfrac{\pi}{2}\mathbb{Z}$. For general $\theta$, $\hat{\Sigma}$ contains zeros because some pixels have no preimage. Thus
\begin{equation}
\hat{\Sigma}^\top \hat{\Sigma}\neq I,\qquad \det(\hat{\Sigma})=0,
\end{equation}
so $\hat{\Sigma}$ is not invertible.

\begin{figure}[htbp]
\centering
\includegraphics[width=\linewidth]{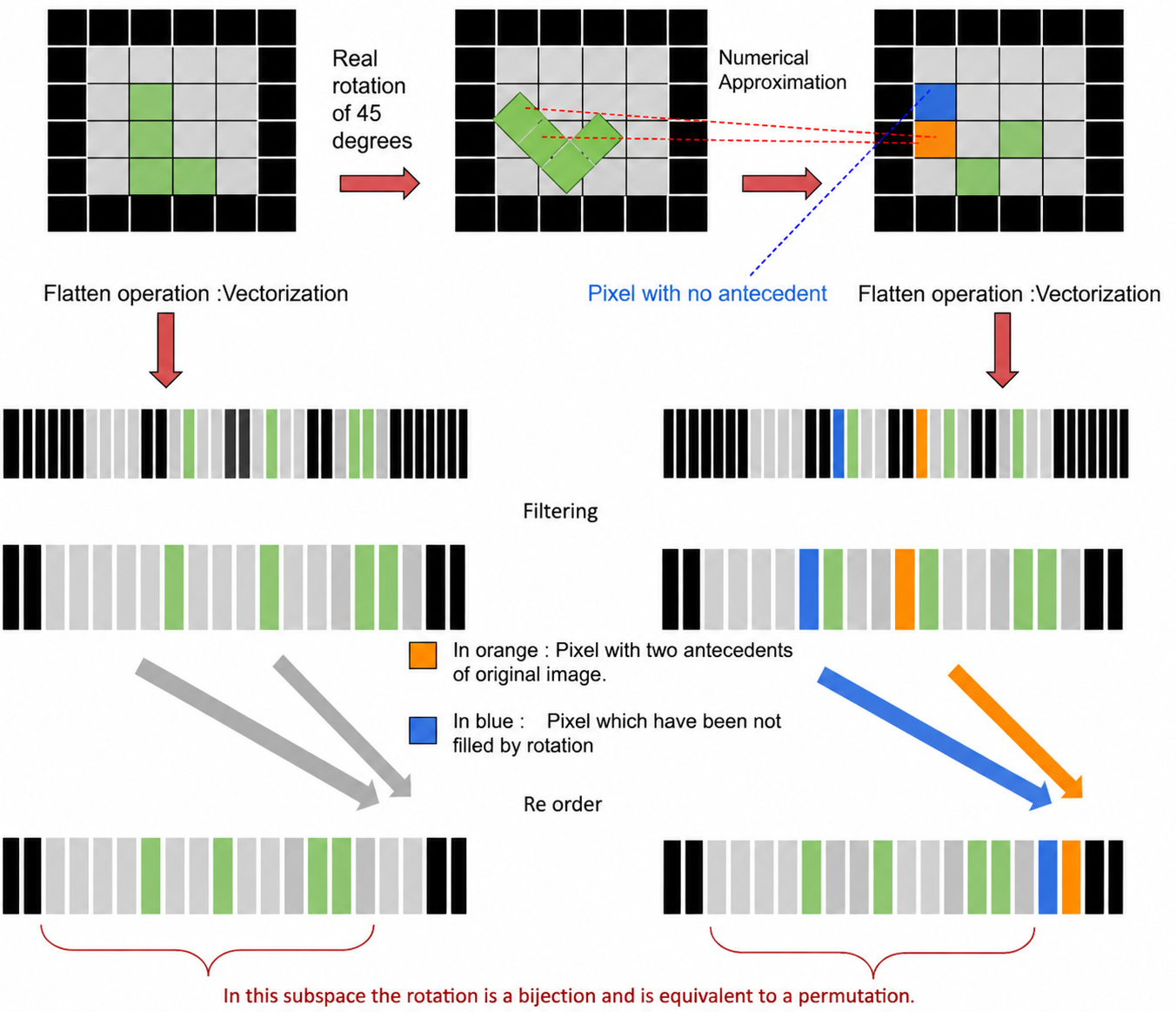}
\caption{Rotation of a discrete image grid produces numerical artifacts: some pixels have no antecedent (blue) while others receive two antecedents (orange). After vectorization and filtering, a subset of pixels can be reordered such that the rotation becomes bijective. In this subspace, the rotation is equivalent to a permutation of vector elements.}
\label{fig:degraded}
\end{figure}

Figure~\ref{fig:degraded} illustrates the effect of a geometric rotation on a discrete image grid and its representation after vectorization. Starting from the original image (top left), a real rotation of $45^\circ$ is applied. Because the image lies on a discrete pixel grid, the rotated image cannot perfectly align with the grid. As a consequence, two numerical artifacts appear: blue pixels correspond to pixels that have no antecedent in the original image, while orange pixels correspond to locations that receive two antecedents due to discretization.

Rotation is therefore not bijective on the full pixel grid, although it reduces to a permutation on a suitably restricted subset of pixels.

\subsection{Setup}

Let $X \in \mathbb{R}^{N \times N}$ denote an input image and $\mathrm{vec}(X)\in\mathbb{R}^{N^2}$ its vectorization. Consider the feature map at layer $\ell$, denoted $F_\ell(X)$. Any convolutional layer with \emph{zero padding} admits the matrix form
\begin{equation}
\mathrm{vec}\big(F_\ell(X)\big) = A\,\mathrm{vec}(X),
\end{equation}
where $A\in\mathbb{R}^{N^2\times N^2}$ is block-Toeplitz and $A\neq 0$ when the kernel is non-zero. A planar rotation by angle $\theta$ on the pixel grid is modeled as
\begin{equation}
\mathrm{vec}\big(\mathrm{rot}_\theta(X)\big) = \hat{\Sigma}\,\mathrm{vec}(X),
\end{equation}
where for $\theta\notin \tfrac{\pi}{2}\mathbb{Z}$ the operator $\hat{\Sigma}$ is \emph{not} a permutation and is non-invertible due to resampling.

\subsection{Non-Equivariance and Centroid Shift}
For any $X$,
\begin{equation}
\begin{split}
\mathrm{vec}\big(F_\ell(\mathrm{rot}_\theta(X))\big) &= A\hat{\Sigma}\,\mathrm{vec}(X),\\
\mathrm{vec}\big(\mathrm{rot}_\theta(F_\ell(X))\big) &= \hat{\Sigma}A\,\mathrm{vec}(X).
\end{split}
\end{equation}
Thus convolution and rotation do not commute in general:
\begin{equation}
A\hat{\Sigma}\neq \hat{\Sigma}A.
\end{equation}

Let $\mathcal{N}=\{X_1,\dots,X_m\}$ be a dataset of upright images and define the centroids
\begin{equation}
C_a=\frac{1}{|\mathcal{N}|}\sum_{X\in \mathcal{N}}F_\ell(X),\quad 
C_b=\frac{1}{|\mathcal{N}|}\sum_{X\in \mathcal{N}}F_\ell\big(\mathrm{rot}_\theta(X)\big).
\end{equation}
Vectorizing and factorizing,
\begin{equation}
\mathrm{vec}(C_a-C_b) = (A-A\hat{\Sigma})\,\mu,
\label{eq:centroid-diff}
\end{equation}
where $\mu=\frac{1}{|\mathcal{N}|}\sum_{X\in \mathcal{N}}\mathrm{vec}(X)$ is the mean image.

The following result shows that this difference is non-zero, and bounds its size, for a single convolutional layer.
\begin{proposition}[Centroid shift]
\label{prop:centroid}
Let $A(w)$ be the convolution operator with kernel weights $w\in\mathbb{R}^k$, and assume that the mean image is not invariant under the discrete rotation, i.e.\ $v_\theta=(I-\hat{\Sigma})\,\mu\neq 0$. Then $\lVert C_a-C_b\rVert>0$ for almost every $w$. Moreover, whenever $A(w)$ is invertible, which also holds for almost every $w$,
\begin{equation}
\sigma_{\min}(A)\,\lVert v_\theta\rVert \;\le\; \lVert C_a-C_b\rVert \;\le\; \sigma_{\max}(A)\,\lVert v_\theta\rVert .
\label{eq:centroid-bound}
\end{equation}
\end{proposition}
\begin{proof}
By Eq.~(\ref{eq:centroid-diff}), $\mathrm{vec}(C_a-C_b)=A(w)\,(I-\hat{\Sigma})\,\mu=A(w)\,v_\theta$. Since $A(w)$ is linear in $w$, there is a matrix $M(v_\theta)$ such that $A(w)\,v_\theta=M(v_\theta)\,w$. Moreover $M(v_\theta)\neq 0$: the kernel that is one at its centre and zero elsewhere gives $A=I$, hence $A\,v_\theta=v_\theta\neq 0$. The set $\{w : A(w)\,v_\theta=0\}=\ker M(v_\theta)$ is therefore a strict linear subspace of $\mathbb{R}^k$ and has Lebesgue measure zero. Likewise, $\det A(w)$ is a polynomial in $w$ that equals $1$ for that kernel, so it vanishes only on a set of measure zero; where $A(w)$ is invertible, the two bounds are the singular-value inequalities $\sigma_{\min}(A)\lVert v\rVert\le\lVert Av\rVert\le\sigma_{\max}(A)\lVert v\rVert$.
\end{proof}
The size of the shift is thus governed by $\lVert v_\theta\rVert$, i.e.\ by how much the discrete rotation by $\theta$ changes the mean image, scaled by the conditioning of the layer.
While our analysis is derived for linearized convolutional operators, the centroid drift persists empirically in deep nonlinear networks. This suggests that the effect propagates through standard nonlinearities, e.g. ReLU and normalization layers, and is not restricted to the linearized setting. 

\subsection{Illustration}

\begin{figure}[htbp]
\centering

\includegraphics[width=\linewidth]{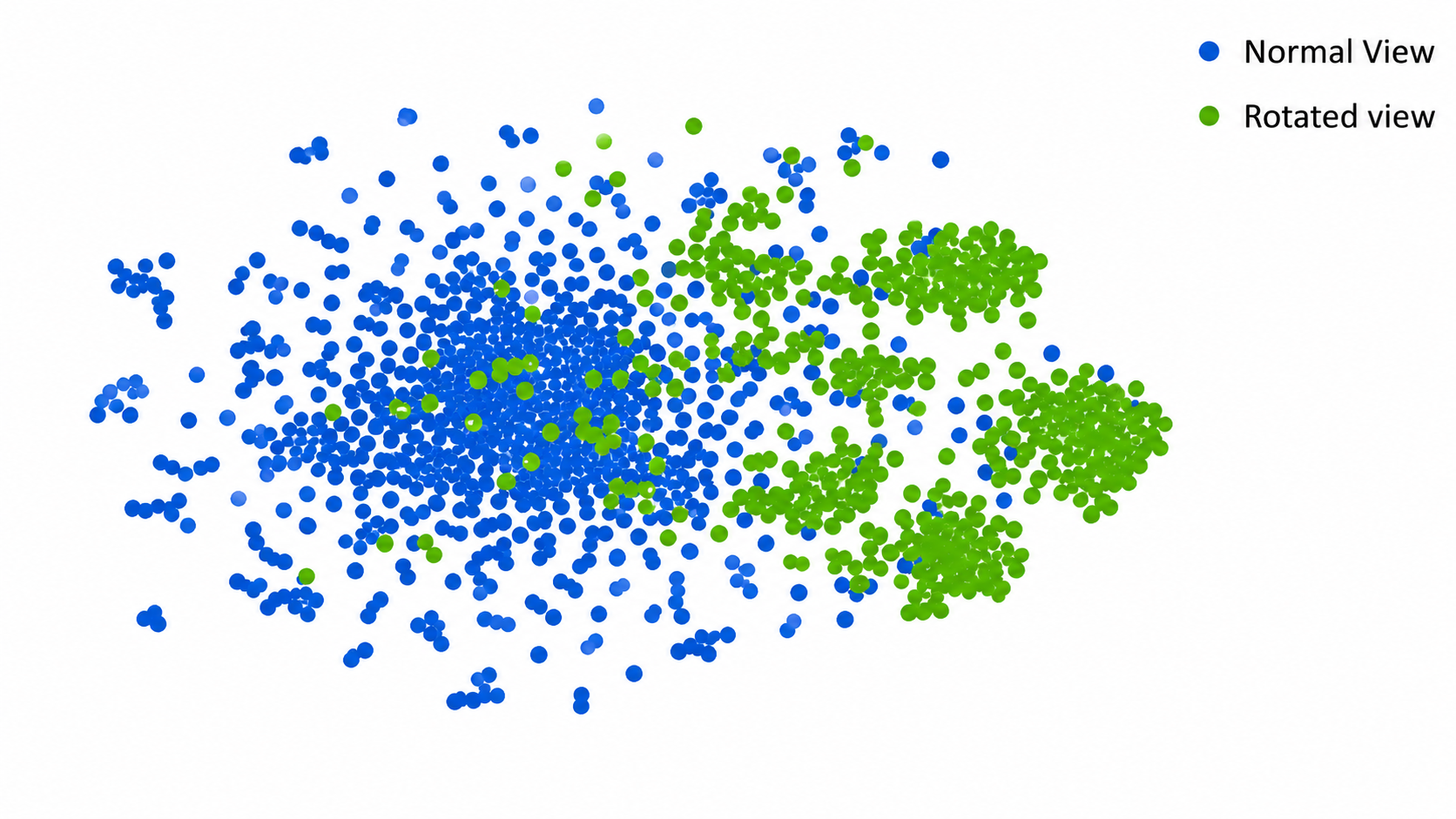}
\caption{A t-SNE visualization of CIFAR-10 feature representations: discrete rotations generate a systematic shift in the feature-space distribution.}
\label{fig:resulted}
\end{figure}

Figure~\ref{fig:resulted} shows the centroid displacement numerically, resulting in angle-dependent clusters in the latent representation.

\section{\uppercase{Our Approach: Angle-Specialized Teachers and Adapter Merging}}

\begin{figure*}[t]
\centering
\includegraphics[width=\textwidth]{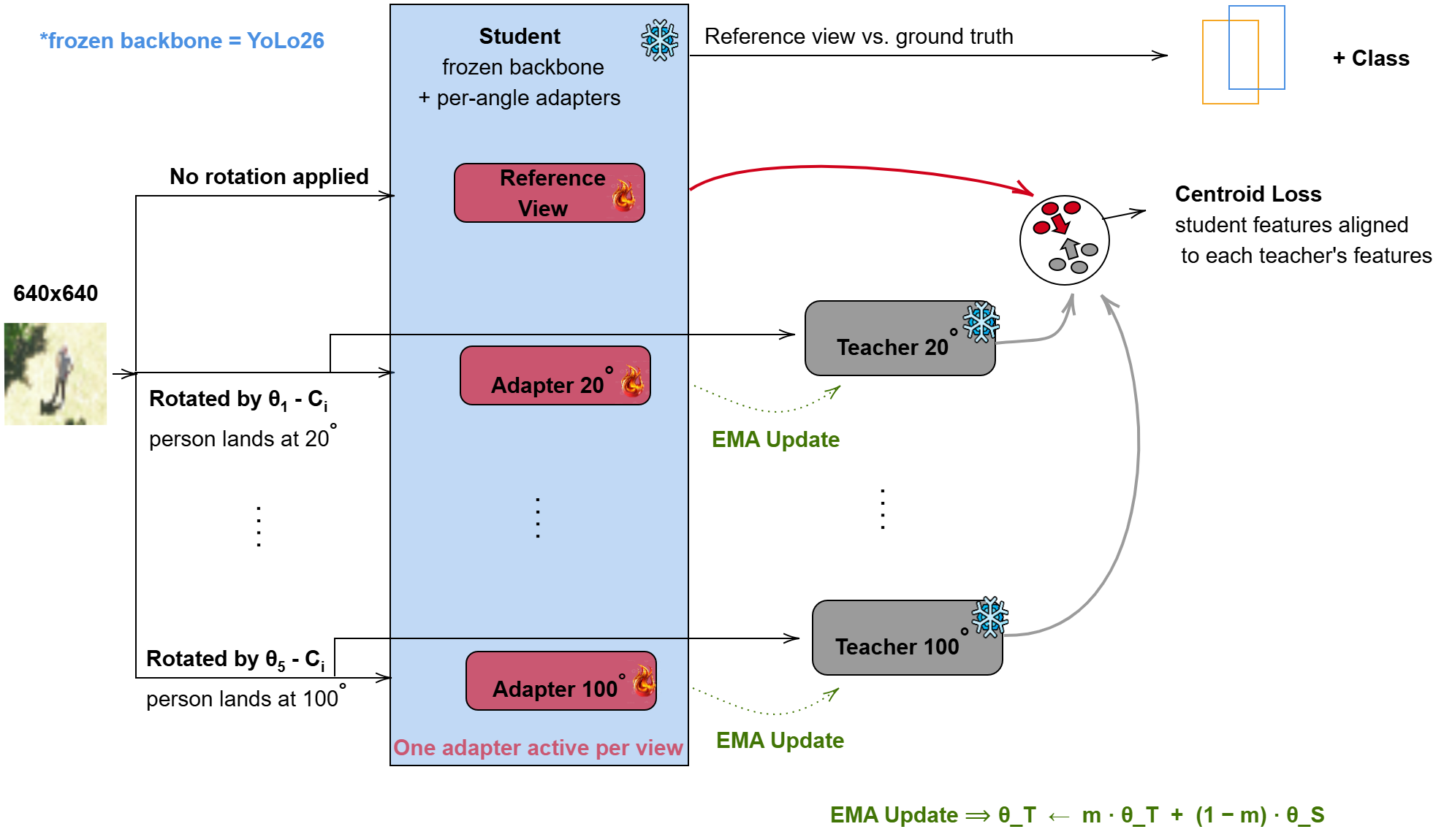}
\caption{Overview of the method. Each tile is presented in $K+1$ views: a
reference view, and one view per anchor angle obtained by rotating the tile by
$\theta_k - c_i$, so that the annotated person lands on the anchor regardless of the
orientation they started from. A single student network, a frozen detector carrying one
low-rank adapter per angle, processes every view with the adapter matching that view.
Each rotated view is additionally processed by its own teacher $T_k$, which receives no
gradients and is updated from the student by an exponential moving average on that angle's
adapter. Three terms form the objective: the detector loss on the reference view, the same
loss on each rotated view at weight $0.1$, and the centroid term aligning the student's
reference-view features to each teacher's rotated-view features. }
\label{fig:architecture}
\end{figure*}

We do not try to make every angle produce identical features. Each angle keeps its own group of features, we only bring the centres of those groups closer together. As we can observe in~Figure~\ref{fig:architecture}, we do this with a set of teachers, each providing a stable
target for views at one orientation.
We use $K = 5$ anchors $\theta_k = k \cdot 20^\circ$, $k = 1,\dots,K$, plus a
reference view $\theta_0$. The reference view is the original image, in which each person appears at their own
orientation. It carries the supervised loss at full weight, and its features are the ones the
centroid loss adjusts, they are pulled towards the features each teacher computes on its own
rotated view. Only the student moves; the teachers receive no gradients. Each anchor has one EMA teacher $T_k$.

\subsection{Main Idea}

Instead of training a single teacher, we use a set of five teachers
\[
T_1,\; T_2,\; T_3,\; T_4,\; T_5,
\]
where teacher $T_k$ is responsible for inputs in which the person appears at
orientation $\theta_k = k\cdot 20^\circ$, so that the anchors are placed at
$20^\circ$ through $100^\circ$. Each teacher follows the student slowly, through an exponential moving average, and copies
only the adapter for its own angle. Teacher $T_1$, for instance, tracks the student's
$20^\circ$ adapter and nothing else. 
\begin{equation}
\label{eq:ema}
w_{T_k} \;\leftarrow\; \alpha\, w_{T_k} \;+\; (1-\alpha)\,\Phi_k(w_S),
\end{equation}
where $w_S$ are the student parameters, $w_{T_k}$ those of teacher $k$, and $\Phi_k(w_S)$
selects the part of the student that belongs to angle $k$: the shared weights together with that angle's adapter.

Because each teacher only ever sees one angular neighbourhood, it can be viewed
as modelling a local region of the rotation group rather than averaging over all
of them. This is what keeps angle-dependent structure from being blurred into a
single mode, as happens with a single global target.

Note that the anchors are defined in the canonicalized frame: since each tile is
rotated by $\theta_k - c_i$, a person at any annotated orientation $c_i$ can be
brought onto any anchor $\theta_k$. The set $\{20^\circ,\dots,100^\circ\}$ is
therefore the range of angular offsets over which invariance is enforced, not a
partition of the rotation range. We keep the number of anchors small because each one adds a teacher and two forward passes to every training step; extending them to the full circle is left for future work.

\paragraph{Training Procedure.}
For each mini-batch:
\begin{enumerate}
  \item \textbf{Generate the rotated views.} We know the orientation $c_i$ of the person in
 each tile $i$. In NOMAD~\cite{russell2024nomad} every video follows a single actor, so a frame contains at most one annotated person; $c_i$ is that person's orientation and is shared by all tiles cut from the frame. To build the view for angle $\theta_k$, we turn that tile by
 $\theta_k - c_i$, which leaves the person sitting exactly at $\theta_k$. Every tile is
 therefore turned by a different amount, chosen so that all of them end up at the same angle.

  \item \textbf{Forward the views.} Only one adapter is active in any forward pass. The
  reference view $x_{\theta_0}$ goes through the student with the $0^\circ$ adapter active.
  Each rotated view $x_{\theta_k}$ ($k \geq 1$) is processed twice: by the student with the
  $\theta_k$ adapter active, and by teacher $T_k$, which always runs with its own adapter.

  \item \textbf{Apply the losses.} The supervised loss is the detector's own training objective (box regression and classification), computed against the ground truth. It is applied at full weight on $x_{\theta_0}$ and at weight $0.1$ on each
  rotated view.

  \item \textbf{Align the centroids.} For each teacher we take the squared difference between
  $C_S(\theta_0)$, computed on the original view, and $C_{T_k}(\theta_k)$, computed on that
  teacher's rotated view, divided by the teacher's own squared magnitude
  (Eq.~(\ref{eq:centroid})). 

  \item Update the student's adapters by backpropagation; update each teacher
  $T_k$ ($k\geq 1$) by EMA on its own angle's adapters.
\end{enumerate}

Teachers receive no gradients; they change only through EMA. All BatchNorm
statistics are kept fixed at their pre-trained values throughout.

\subsection{LoRA-Style Angle-Specific Feature Adaptation and Merging}
\label{sec:lora}

\begin{figure}[t]
\centering
\includegraphics[width=\linewidth]{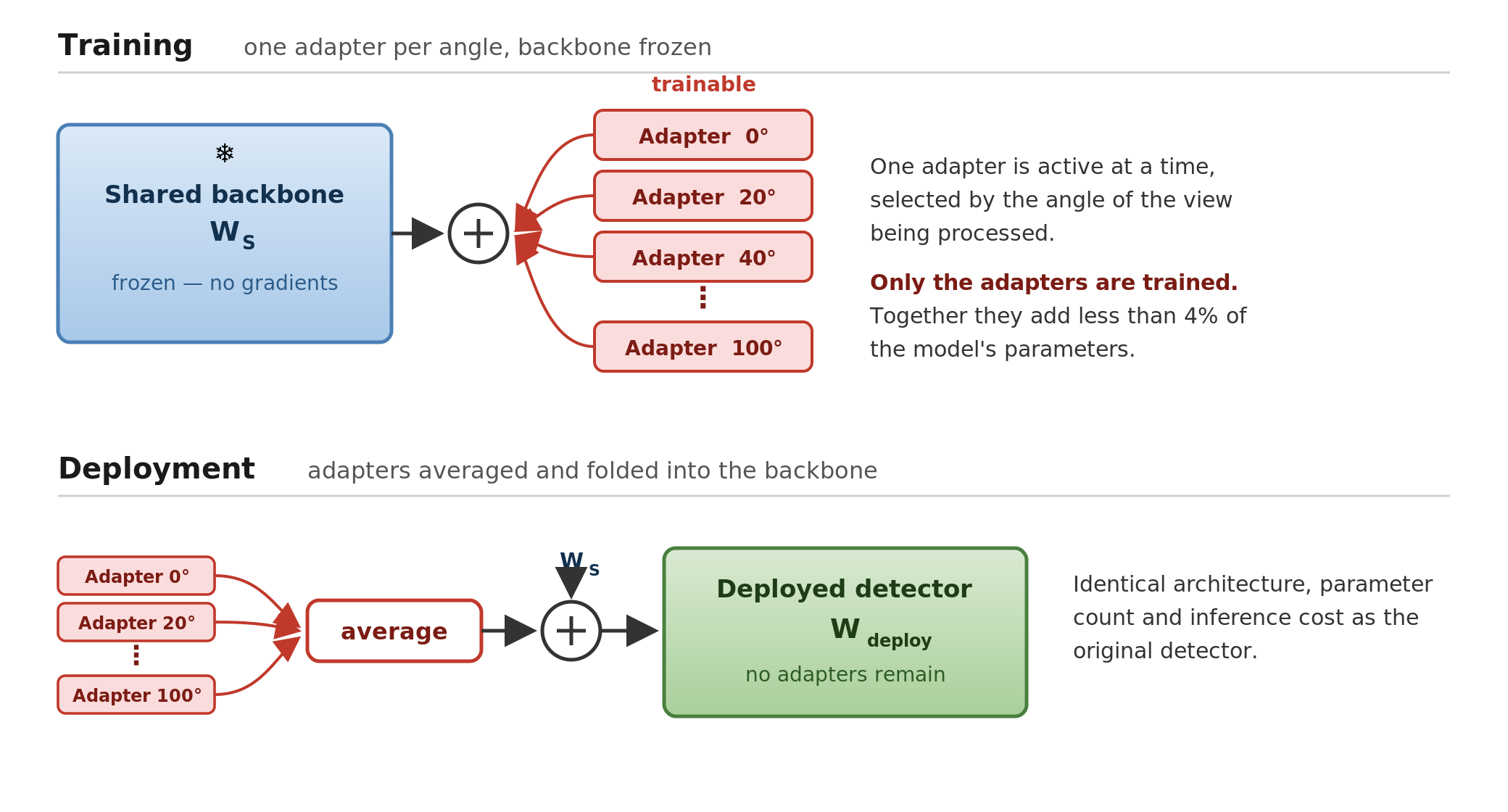}
\caption{Per-angle adapters over a frozen detector. During training only the adapters
receive gradients, one per angle. At deployment their updates are averaged and
folded into the shared weights, so the deployed detector is identical in architecture,
size and inference cost to the original.}
\label{fig:adapter-merge}
\end{figure}

Each angle has a small correction of its own, on top of a detector that stays unchanged. The correction for $\theta_k$ is trained by the supervised loss on the view rotated to $\theta_k$, and teacher $T_k$ follows it through Eq.~\eqref{eq:ema}; each teacher therefore adapts to its own angle, and the target it provides is specific to that angle. To allow fine-grained angular specialization without duplicating full network parameters, we use low-rank angle adapters following the LoRA formulation.

Giving each angle its own copy of a layer's weights would multiply the size of the
network. We instead keep one shared copy and let each angle add a low-rank correction.
Viewing the kernel as a matrix $W_S$, with input channels and spatial extent flattened,
the version used at angle $k$ is
\begin{equation}
\label{eq:lora}
W_{T_k} = W_S +  U_k V_k^{\top},
\end{equation}
where $U_k$ and $V_k$ have $r$ columns each: $V_k$ selects $r$ directions in the layer's
input, and $U_k$ writes them back into its output. 

Adapters are instantiated for every angle in $\{0^\circ, 20^\circ, \dots, 100^\circ\}$.
Note that this includes a reference adapter at $0^\circ$: the reference view has no
teacher, but its adapter is trained by the full supervised loss and is the only one the centroid term reaches. It also participates in the merge described below.

\noindent\textbf{Merging at inference.}
The per-angle adapters are not used individually at test time. Instead we average their
low-rank updates, including the reference adapter, and fold the result into the shared
weights (Figure~\ref{fig:adapter-merge}),
\begin{equation}
\label{eq:merge}
W_{\text{deploy}} = W_S + \frac{1}{K+1}
\sum_{k=0}^{K} U_k V_k^{\top},
\end{equation}
so that the deployed network contains no adapters at all and is identical in
architecture, size and inference cost to the original detector.

Averaging the adapters at the end may look as though it discards the specialization built during training. The merge changes only the weights of the adapted convolutions; the rest of the detector is exactly the base detector. To see what it keeps, let $f(W)$ be the detector's raw output on a given input, before any post-processing, as a function of the weights of the adapted layers. If $f$ is differentiable at $W_S$, then $f(W_S+\Delta)=f(W_S)+Df(W_S)\,\Delta+o(\lVert\Delta\rVert)$; applying this to each correction $\Delta_k=U_kV_k^{\top}$ and to their average in Eq.~\eqref{eq:merge} gives
\begin{equation}
\label{eq:first-order}
f(W_{\text{deploy}}) = \frac{1}{K+1}\sum_{k=0}^{K} f(W_S + \Delta_k) + o\big(\max_k \lVert \Delta_k \rVert\big).
\end{equation}
To first order in the corrections, the merged detector therefore computes the average of the outputs of the $K+1$ adapted detectors: an ensemble at the cost of a single network. The approximation is good when the corrections are small; ours start at zero and are trained with a small learning rate and a norm penalty. The merge thus keeps each angle's correction as an equal share of this average, not as a separate behaviour. 

\subsubsection{Instantiation for Detection}
\label{sec:detection-instantiation}

For drone-based person detection, we use a YOLO26m \cite{jocher2026ultralyticsyolo26unifiedrealtime} detector as the student and teachers. 

\paragraph{Adapters.}
Per-angle low-rank adapters are injected into the last three backbone blocks (layers $8$--$10$: C3k2, SPPF and C2PSA) and into the last neck block before the detection head (layer $22$, C3k2).

\paragraph{Supervised term.}
The supervised loss is the standard detector objective. It is applied at full weight to
the original view and, with weight $0.1$, to each rotated view using the correspondingly
rotated boxes:
\begin{equation}
\mathcal{L}_{\text{sup}}^{\text{det}}
= \mathcal{L}_{\text{det}}(S(x_{\theta_0}), y)
+ 0.1 \sum_{k=1}^{K} \mathcal{L}_{\text{det}}\!\left(S(x_{\theta_k}), R_{\theta_k}(y)\right),
\end{equation}
where $R_{\theta_k}(y)$ re-boxes the ground truth for the rotated view. The rotated views use the same angle set as the rotation-augmentation baseline.

\paragraph{Centroid term.}
Averaging a feature map over its spatial positions leaves one number per channel. We call
this vector the channel descriptor, and compute it for the student on the original view
and for teacher $T_k$ on its rotated view. The two should agree: the teacher is looking at
the same person seen at a different orientation, so any gap between the descriptors is
rotation-induced drift. We penalise that gap relative to the teacher's own magnitude,
\begin{equation}
\label{eq:centroid}
\delta\big(C_S,\, C_{T_k}\big)
= \frac{\lVert C_S - C_{T_k} \rVert^{2}}{\lVert C_{T_k} \rVert^{2} + \varepsilon},
\end{equation}
so that layers with large activations do not dominate the objective. The centroid loss is
this quantity summed over the $K$ teachers and averaged over the images in the mini-batch
and over the three feature maps passed to the detection head (the outputs of layers 16, 19 and 22). It enters the total loss with weight $\lambda_c = 30$. Teacher descriptors are detached and $\varepsilon = 10^{-6}$.

\paragraph{Training details.}
Each adapter has rank $r=4$ and is added with unit scale, as in Eq.~\eqref{eq:lora}. $V_k$ is initialized with Kaiming-uniform values and $U_k$ with zeros, so training starts exactly from the base detector. During training, the adapters add $0.73$\,M trainable parameters ($3.4\%$ of the detector). We use AdamW with learning rate $10^{-5}$ and weight decay $10^{-4}$, a linear warm-up over the first 5 epochs followed by cosine decay to $10^{-6}$ on a 50-epoch schedule, and batches of 16 tiles. The EMA momentum $\alpha$ in Eq.~\eqref{eq:ema} grows linearly from $0.999$ to $0.9999$ over the schedule. A small penalty $10^{-3}\sum \lVert U_k V_k^{\top} \rVert_F$, summed over all adapted layers and angles, keeps the adapters small. Rotated views use bilinear interpolation with grey padding.

\section{\uppercase{Experiments}}
\label{sec:experiments}
\subsection{Dataset and Evaluation Protocol}

We validate the proposed mechanism in two settings: a controlled classification setting with
synthetic test-time rotation, and real-world aerial detection with naturally occurring
rotation. The angle-specialized teachers and the feature-centroid alignment term are common
to both. The rest differs: the supervised term takes each task's native form, the KL consistency term is used for CIFAR-10 but not for detection (its weight is $0$ there, so the teachers act through the centroid term alone),
the optimization details are set separately, and the detection setting additionally uses
per-person orientation labels to place each person on its anchor, and averages the per-angle
adapters into the detector's weights at inference.

\paragraph{CIFAR-10 (classification).}
We use the standard CIFAR-10 \cite{krizhevsky2009learning} train/test split with images at $32\times32$.
During training we generate rotated views $x_{k\cdot 10^\circ}$ for
$k \in \{0,\dots,K\}$. The supervised term is cross-entropy and the consistency
term is the temperature-scaled KL divergence between student and teacher
outputs. At test time we evaluate Top-1 accuracy under
rotations $\theta \in \{0^\circ, 5^\circ, 10^\circ, 20^\circ, 30^\circ\}$
applied to the test set. To quantify rotation-induced drift we additionally
report the centroid-displacement norm
$\delta(\theta) = \lVert C(\theta) - C(0^\circ) \rVert_2$.

\paragraph{DOTA (aerial object).} 
We use DOTA~\cite{XIA}, where objects naturally appear under diverse in-plane orientations. To evaluate rotation robustness in a controlled setting, we derive a four-class classification subset from the original detection annotations by extracting object-centered crops from the plane, small-vehicle, large-vehicle, and ship categories. Each crop inherits its original DOTA category label and is resized to the classifier input resolution. We use a YOLOv8-M classification backbone to retain a CNN architecture representative of the YOLO family used in our downstream detection experiments, while isolating rotation robustness from localization errors. At test time, we apply synthetic in-plane rotations and report Top-1 classification accuracy at different angles. This experiment provides an intermediate setting between CIFAR-10 and full aerial detection on NOMAD, allowing us to assess whether the proposed approach remains effective on small objects from real aerial imagery.

\paragraph{NOMAD (aerial detection).}
NOMAD~\cite{russell2024nomad} is an aerial person-detection benchmark captured
from a drone at five altitudes (10--90\,m). Higher altitudes yield
progressively smaller objects and stronger naturally occurring in-plane
rotation, providing a realistic testbed for rotation-induced feature drift
without synthetic augmentation. Because pedestrians at high altitude span only
a few pixels, we slice every frame into $640\times640$ tiles at native
resolution and train and evaluate at the tile level; we do not merge
detections back into full frames. We treat the task as single-class person
detection.

\paragraph{Split.}
NOMAD contains 100 actors. We use an actor-disjoint split of 81 training and
19 validation actors, stratified so that acquisition conditions (season,
location, weather) are represented on both sides.

\paragraph{Orientation labels.}
For every annotated person we estimate an in-plane orientation $c$
($0^\circ$ = upright) by segmenting the person with SAM~2~\cite{ravi2025sam} and
estimating body keypoints with YOLOv8-pose~\cite{yolov8_ultralytics}, combining the segmentation
principal axis with the head direction to resolve the sign. At the two highest
altitudes ($70$ and $90$\,m) the near viewpoint makes pose estimation
unreliable, and the labels were verified and corrected manually. These labels
are used only at training time, to rotate each crop by $\theta_k - c$;
evaluation never uses them.

\paragraph{Models compared.}
All detectors use the YOLO26m architecture and the same split, and differ in how rotation is handled:
(i) a \emph{base} detector, initialized from COCO-pretrained weights and fine-tuned on the original tiles with SGD (learning rate $0.005$, batch size 8, one warm-up epoch, cosine schedule);
(ii) a \emph{rotation-augmented} detector, trained with the same recipe on the original tiles plus one rotated copy of every tile at an angle drawn from $\{20^\circ,40^\circ,\dots,100^\circ\}$, so that every upright tile is still seen;
(iii) a \emph{steerable} baseline, a C8-equivariant backbone built with e2cnn~\cite{weiler2019general}, which cannot be initialized from COCO weights and is therefore trained from scratch, with the optimizer selected automatically by Ultralytics (MuSGD, learning rate $0.01$);
(iv) \emph{ours}, the frozen base detector with per-angle adapters trained as in Sec.~\ref{sec:detection-instantiation} and merged as in Eq.~\eqref{eq:merge}.

\subsection{Classification Results }

\begin{table}[t]
\centering

\caption{Top-1 accuracy (\%) under test-time rotations.}
\label{tab:rotation-accurate}
\small
\setlength{\tabcolsep}{3pt}
\begin{tabular}{llcccc}
\toprule
Dataset & Method & 5° & 10° & 20° & 30° \\
\midrule
\multirow{5}{*}{CIFAR-10}
& Baseline CNN & 87.2 & 79.3 & 61.4 & 48.9 \\
& + Rot. Aug. & 90.4 & 86.3 & 77.1 & 65.2 \\
& Single EMA & 91.8 & 87.6 & 79.4 & 67.1 \\
& Ours (K EMA) & 93.1 & 92.2 & 88.3 & 83.7 \\
& Ours + LoRA & \textbf{93.6} & \textbf{92.9}
& \textbf{89.5} & \textbf{85.9} \\
\midrule
\multirow{4}{*}{DOTA}
& Student & 41.2 & 36.5 & 29.7 & 24.4 \\
& + Rot. Aug. & 44.9 & 41.6 & 35.7 & 30.5 \\
& Mean Teacher & 46.0 & 43.2 & 37.8 & 32.1 \\
& Ours & \textbf{48.4} & \textbf{47.1}
& \textbf{44.2} & \textbf{41.0} \\
\bottomrule
\end{tabular}

\end{table}
Table~\ref{tab:rotation-accurate} reports accuracy (Top-1 \%) under test-time rotations. We observe that the baseline CNN suffers a large performance drop as the angle increases. Classical rotation augmentation partially mitigates this, but \emph{does not remove the centroid shift}. The single EMA teacher improves stability, but the proposed $K$-teacher ensemble significantly improves robustness across all angles. Adding LoRA adapters further strengthens invariance. To complement the CIFAR-10 experiments, we evaluate on DOTA \cite{XIA}.
We evaluate robustness under rotation on DOTA using a YOLOv8-M classifier and compare against rotation augmentation and Mean Teacher baselines. Our objective is not to establish a new state of the art on DOTA, but to assess whether reducing rotation-induced feature drift improves robustness under aerial-viewpoint variations.

\begin{figure}[htbp]
\centering
\includegraphics[width=\linewidth]{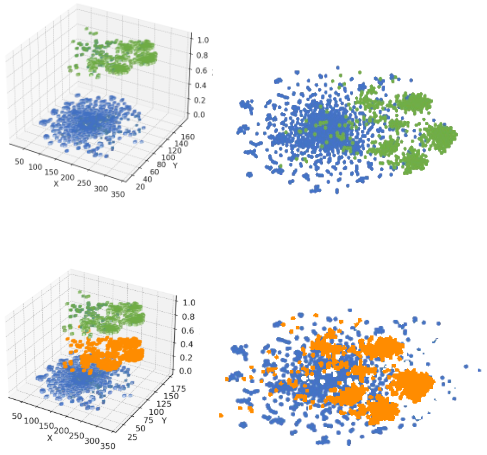}
\caption{t-SNE visualization of feature space. Blue: original images; green: rotated $45^\circ$ images; orange: rotated $45^\circ$ images after training with our method. The proposed approach reduces rotation-induced centroid drift.}
\label{fig:centroid-shift}
\end{figure}

The multi-teacher approach reduces the centroid drift by more than $50\%$ compared to rotation augmentation, confirming that the proposed strategy effectively suppresses rotation-induced feature shifts. Figure~\ref{fig:centroid-shift} shows the effect and Table~\ref{tab:ablation} reports $\delta(\theta)$.

\subsection{Drone-Based Detection}
\label{sec:detection-results}

\begin{table}[h]
\centering
\caption{Detection on the original NOMAD validation tiles, reported as percentages.
All models use the same data split; their training is described in Sec.~\ref{sec:experiments}. Ours is the mean over four seeds of our training step (standard deviation below $0.01$); the other models are trained once.}
\label{tab:nomad-upright}
\small
\setlength{\tabcolsep}{4pt}
\begin{tabular}{lcc}
\toprule
Method & mAP@50 & mAP@50--95 \\
\midrule
Base detector (YOLO26m)                   & 66.1 & 42.8 \\
Rotation augmentation           & 65.9 & 42.1 \\
Steerable CNN (C8, scratch)     & 61.8 & 38.3 \\
\textbf{Ours (merged adapters)} & \textbf{67.3}\,\textcolor{red}{(+1.2)}
                                & \textbf{43.2}\,\textcolor{red}{(+0.4)} \\
\bottomrule
\end{tabular}

\end{table}

Table~\ref{tab:nomad-upright} reports performance on the unmodified validation tiles.
Our merged detector improves on the base detector it is built from, at no additional
inference cost. Rotation augmentation makes the contrast plain: it lets rotated views
reshape the whole network, and finishes a little below the baseline detector.
Ours starts from the trained base detector instead: the rotated views only reach low-rank corrections to $27$ of its convolutions, these corrections are averaged at the end, and every other weight of the base detector is kept.

The steerable network trails the rest. Lacking an equivariant counterpart to
COCO-pretrained weights, it is the only model here trained from scratch; pretraining an
equivariant backbone at comparable scale was beyond our compute budget.

\section{\uppercase{Ablation Studies}}
\subsection{Loss Components}

We ablate the two consistency terms on CIFAR-10 to isolate their contributions. Table~\ref{tab:ablation} reports both the centroid-displacement norm
$\delta(30^\circ)$ (lower is better, normalized so the baseline equals $1.00$)
and Top-1 accuracy at $30^\circ$. Each term alone reduces drift and improves
accuracy, and the two are complementary: the KL consistency term aligns
predictions while the centroid term directly targets feature-space drift.
Combining them gives the largest reduction in drift ($0.46$, a $54\%$ decrease)
and the highest accuracy ($85.9\%$), confirming that the accuracy gains track
the reduction in rotation-induced centroid shift.

\begin{table}[t]
\centering

\caption{Ablation of loss components on CIFAR-10, evaluated at a test-time rotation of
$30^\circ$. $\delta$ is the $\ell_2$ centroid-displacement norm, normalized so the
baseline equals $1.00$. Both terms contribute, and they are complementary.}
\label{tab:ablation}
\begin{tabular}{cccc}
\toprule
KL & Centroid & $\delta$~($\downarrow$) & Top-1~($\uparrow$) \\
\midrule
           &            & 1.00 & 65.2 \\
\checkmark &            & 0.74 & 79.4 \\
           & \checkmark & 0.68 & 80.1 \\
\checkmark & \checkmark & \textbf{0.46} & \textbf{85.9} \\
\bottomrule
\end{tabular}

\end{table}

\subsection{Drone-Based Detection: Qualitative Results}

\begin{figure}[htbp]
\centering
\includegraphics[width=1\linewidth]{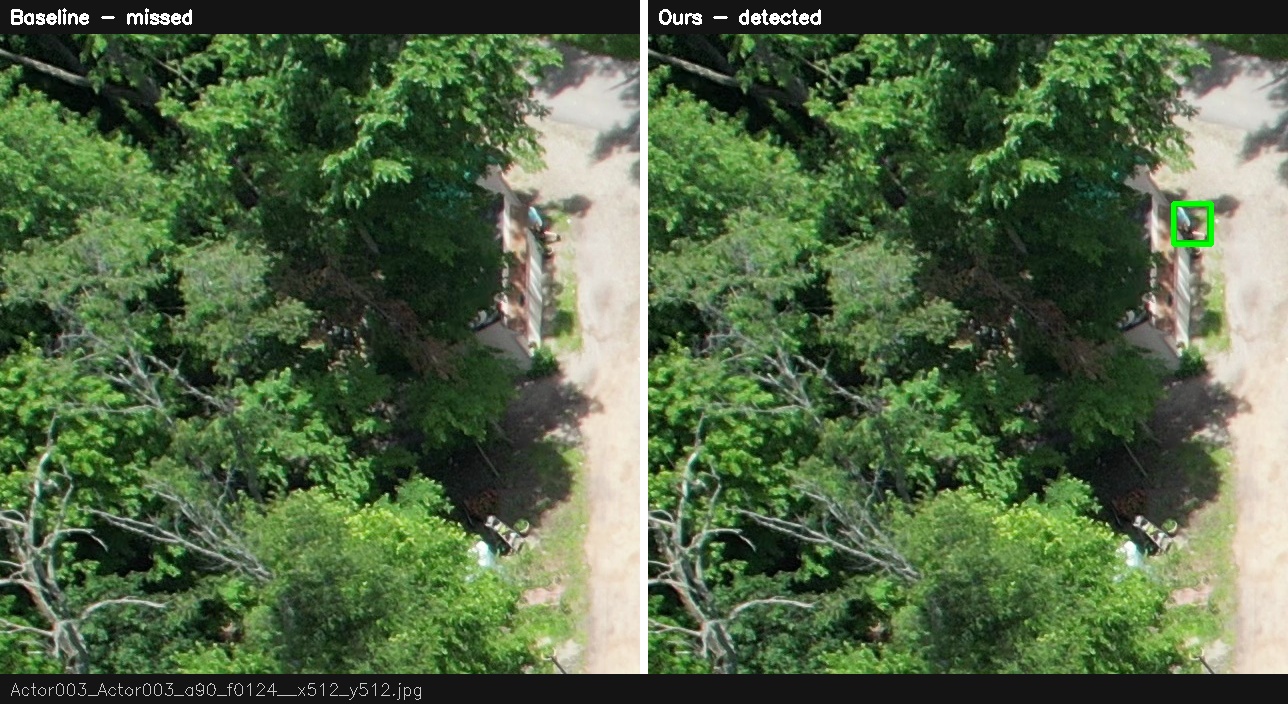}

\includegraphics[width=1\linewidth]{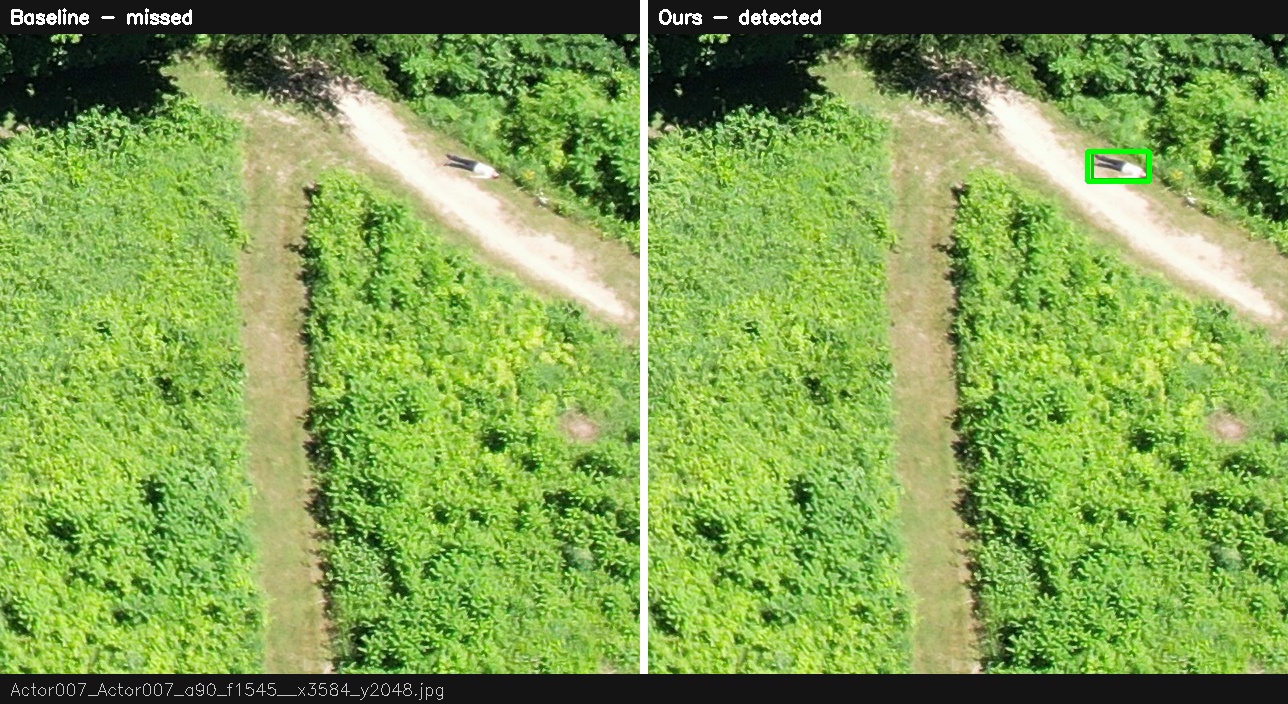}

\caption{Qualitative comparison at 90 m altitude. Left: Baseline (YOLO26m). Right: our method. In both examples the baseline misses a rotated person that our method detects.}
\label{fig:abl_figure}
\end{figure}

Figure~\ref{fig:abl_figure} shows two cases where the baseline misses a person and our
model finds them. In the first the person is only partly visible, turned away from the
drone and rotated in the image plane. In the second the person is lying on the ground, at
roughly $-90^\circ$. Both are far from the upright pose.

\section{\uppercase{Conclusion}}
Rotating an image on a pixel grid moves the centroid of its features. For a convolutional layer the shift is non-zero for almost every kernel, and its size is governed by how much the rotation changes the mean image (Proposition~\ref{prop:centroid}); rotation augmentation does not remove it. We reduce this shift by freezing the detector, training one small adapter per orientation, and pulling the features of the original image towards those that slowly updated copies of the detector compute on rotated views. The adapters are then averaged into the weights: the deployed detector has the same architecture, size and inference cost as the original, and differs from it only in the weights of the adapted layers.

\paragraph{Future work.}

Two directions follow. The first is altitude. A drone always knows how high it is flying, so this information is free, but we do not use it. It could choose which adapters to apply, instead of one averaged set for every height. The second is what comes after detection. Finding a person is only the first step: a rescue system must also follow that person and understand what they are doing. Rotation affects these steps as well. NOMAD is recorded as video, so the data is already there. We plan to build a pipeline that detects a person, tracks them, and recognises their behaviour.

\noindent\textbf{Acknowledgment.} This work was carried out as part of the Intelligent Mapping project, a component of the IRIMA Platforms project, funded by the French ANR (grant
no. ANR-22-EXIR-0008). The work also received support from the EUR SPECTRUM of Universit\'{e} C\^{o}te d'Azur, France and  in part by the Natural Sciences and Engineering Research Council of Canada.

\bibliographystyle{apalike}
{\small
\bibliography{example}}

\end{document}